\documentclass{article}
\usepackage{iftex}
\ifPDFTeX
  \usepackage[T1]{fontenc}
  \usepackage[utf8]{inputenc}
\fi
\usepackage{amsmath,amssymb,graphicx,booktabs,tabularx,array}
\usepackage[preprint]{corl_2026}
\ifPDFTeX\else
  \usepackage{fontspec}
  \IfFontExistsTF{texgyretermes-regular.otf}{%
    \setmainfont{texgyretermes}[Extension=.otf,UprightFont=*-regular,BoldFont=*-bold,ItalicFont=*-italic,BoldItalicFont=*-bolditalic]%
    \setsansfont{texgyreheros}[Extension=.otf,UprightFont=*-regular,BoldFont=*-bold,ItalicFont=*-italic,BoldItalicFont=*-bolditalic]%
    \setmonofont{lmmono10-regular.otf}%
  }{}
\fi
\IfFileExists{xurl.sty}{\usepackage{xurl}}{}
\usepackage{placeins,caption}
\newcolumntype{Y}{>{\raggedright\arraybackslash}X}
\newcommand{\tabnote}[1]{\par\smallskip{\footnotesize\raggedright #1\par}}
\title{Scenario-Driven Post-Training of\\
End-to-End Autonomous Driving Models\\
via Dual-Source Trajectory Distillation}
\author{Wei~Liu$^{1}$\hspace{6pt}Fengxiang~Guo$^{1}$\hspace{6pt}Yonggang~Liu$^{2}$\hspace{6pt}Fuxing~Wei$^{1}$\hspace{6pt}Zheng~Chen$^{1*}$\hspace{6pt}Bowen~Chen$^{1*}$\\[5pt]
{\normalfont\small $^{1}$Faculty of Transportation Engineering, Kunming University of Science and Technology,}\\
{\normalfont\small Kunming 650050, China}\\[2pt]
{\normalfont\small $^{2}$State Key Laboratory of Mechanical Transmissions and the College of Mechanical}\\
{\normalfont\small and Vehicle Engineering, \mbox{Chong\kern-0.025em{}qing} University, \mbox{Chong\kern-0.025em{}qing} 400044, China}}
\hypersetup{pdftitle={Scenario-Driven Post-Training of End-to-End Autonomous Driving Models via Dual-Source Trajectory Distillation},pdfauthor={Wei Liu, Fengxiang Guo, Yonggang Liu, Fuxing Wei, Zheng Chen, and Bowen Chen}}
\hypersetup{pdfsubject={Research preprint}}
\begin{document}
\maketitle
\raggedbottom
\begingroup
\renewcommand{\thefootnote}{\fnsymbol{footnote}}
\footnotetext[1]{Corresponding authors: Zheng Chen (\href{mailto:chen@kust.edu.cn}{chen@kust.edu.cn}) and Bowen Chen (\href{mailto:cbw@stu.kust.edu.cn}{cbw@stu.kust.edu.cn}).\\
Other authors: \href{mailto:lw@stu.kust.edu.cn}{lw@stu.kust.edu.cn}, \href{mailto:gfx@kust.edu.cn}{gfx@kust.edu.cn}, \href{mailto:andylyg@cqu.edu.cn}{andylyg@cqu.edu.cn}, \href{mailto:wfx@kust.edu.cn}{wfx@kust.edu.cn}.\\
Yonggang Liu and Zheng Chen are Senior Members of the IEEE.}
\endgroup
\begin{abstract}
Adapting to complex traffic interactions remains challenging for vision-based end-to-end autonomous driving models.
Although corrective post-training can improve planning in targeted scenarios, it may compromise previously learned behaviors.
Moreover, simply increasing the volume of training data does not necessarily improve adaptation, while repeatedly computing unchanged planning representations incurs unnecessary computational overhead.
To address these challenges, this paper proposes a scenario-driven post-training framework that integrates interactive scenario construction, dual-source trajectory distillation, and planning input reuse.
Specifically, an interactive scenario suite termed \textsc{ADISS-20} is introduced, consisting of 20 routes systematically designed to capture diverse traffic interactions, varying levels of complexity, and different road geometries.
Corrections from a privileged teacher are integrated with predictions from the initial model to balance behavioral adaptation and preservation, while frozen planning representations are cached and reused across optimization iterations to reduce redundant computation.
The proposed framework is instantiated on UniAD and evaluated on Bench2Drive v0.0.4 with the teacher disabled.
Using 11,055 corrective samples collected from only 15 active routes, the \textsc{ADISS-20} correction-only model achieves a mean Driving Score of 44.19 across all 220 routes, exceeding the published UniAD reference of 38.69 by 5.50 points.
Among five locally evaluated models on 44 development routes, it achieves the highest Driving Score of 47.19, outperforming the 46.31 baseline and historical 64-route adaptations scoring 40.15 and 37.22.
These results, reinforced by progress--penalty decomposition and matched-budget retention analyses, suggest that carefully designed interactive scenarios can enable effective closed-loop adaptation with substantially reduced requirements for corrective data collection.
\end{abstract}

\section{Introduction}\label{sec:intro}

Vision-based driving planners face two decisions at a pedestrian crossing.
They must yield as a pedestrian enters the lane and resume driving once the path clears.
A correction that teaches a planner to stop can also change how readily it moves forward in other situations.
How can a planner learn from interventions while preserving its response to routine traffic?

End-to-end systems such as ST-P3~\cite{hu2022stp3} and UniAD~\cite{hu2023uniad} learn to plan from camera observations.
ThinkTwice explores scalable decoders with camera and LiDAR inputs~\cite{jia2023thinktwice}, while DriveAdapter decouples perception from planning~\cite{jia2023driveadapter}.
Momentum-aware planning addresses consistency across successive decisions~\cite{song2025momad}.
Once the vehicle acts on a plan, its next observation depends on that decision.
TrafficSim models how multiple road users interact in simulation~\cite{suo2021trafficsim}.
Related work couples prediction and planning in both directions~\cite{zhao2026bipp}, refines candidate trajectories in response to other agents~\cite{chen2026graphgame}, and studies collaborative decisions in mixed traffic~\cite{chen2025collaborative}.
As a vehicle acts on its own predictions, small errors can accumulate and lead it into states rarely seen in demonstrations~\cite{ross2011dagger,bansal2019chauffeurnet}.

\emph{Selecting corrective examples.}
Safety-critical interactions are rare in routine driving logs~\cite{ding2023scenario}.
One way to create such encounters is to perturb the trajectories of surrounding vehicles~\cite{wang2021advsim,hanselmann2022king} or sample from a learned traffic prior~\cite{rempe2022strive}.
CAT incorporates adversarial scenarios into closed-loop training~\cite{zhang2023cat}.
AuthSim generates safety-critical scenarios for testing~\cite{yang2025authsim}, and behavior diffusion models simulate the actions of traffic participants~\cite{huang2026vbd}.

\begin{figure}[tbp]
\centering
\includegraphics[width=\linewidth]{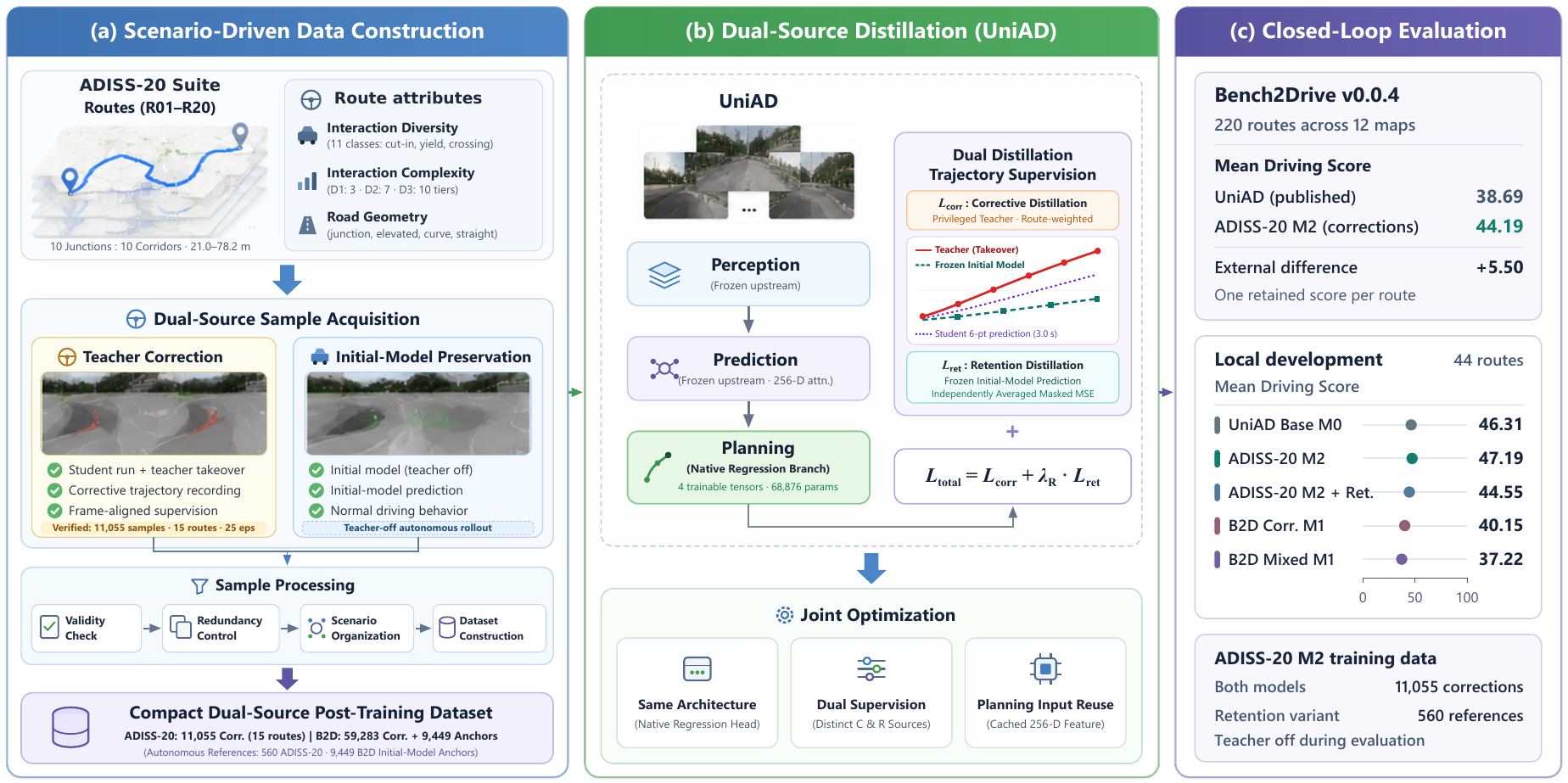}
\caption{Scenario-driven post-training and evaluation. (a)~Teacher interventions supply corrections, and separate drives by the initial planner $M_0$ supply references. (b)~The UniAD trajectory head learns from cached inputs with an optional retention loss. (c)~The full Bench2Drive evaluation compares the correction-only model $M_2$ with a published UniAD score. Local comparisons pair checkpoints on the same development routes.}
\label{fig:framework}
\end{figure}

Even within a difficult encounter, only part of the drive may require intervention.
Imitation learning methods expose learners to deviations by injecting noise during data collection~\cite{laskey2017dart} or let a human expert decide when to take control~\cite{kelly2019hgdagger}.
A teacher with access to privileged information can also provide supervision for a camera-based policy~\cite{chen2020lbc,zhang2021roach}.
Other work uses simulated rollouts to fine-tune tokenized traffic models~\cite{zhang2025catk} or learns preferences from expert takeovers~\cite{liu2026takead}.
A student may struggle to reproduce decisions based on information its sensors cannot provide~\cite{nguyen2026lead}.
The proposed method in Figure~\ref{fig:framework} uses only commands issued while the teacher controls the vehicle.
Each command is paired with the student's planning input from the same instant.

\emph{Defining what to preserve.}
Continual learning can preserve earlier predictions through distillation~\cite{li2016lwf} or limit changes to parameters important for earlier tasks~\cite{kirkpatrick2017ewc}.
In transfer learning, a related strategy penalizes departures from pretrained weights~\cite{li2018l2sp}.
Driving policies can also be refined using rollouts as demonstrations~\cite{garciacobo2025road} or by adding specialist modules~\cite{liu2026r2se}.
Here, a retention loss uses trajectories from separate autonomous drives by the initial planner.
The choice of reference matters because UniAD can adjust its waypoints for collision avoidance after the trajectory head has produced them~\cite{hu2023uniad}.
Even the unchanged head can therefore disagree with the plan sent to the controller.
Comparing the initial and adapted heads on identical inputs isolates the change in their predictions.

\emph{Connecting offline fit to driving behavior.}
Comparing training objectives on the same observations requires a consistent input to the trajectory head.
Frozen weights alone do not guarantee fixed features if trainable prompts enter upstream attention layers~\cite{jia2022vpt}.
Building on feature reuse in transfer learning~\cite{yang2024cachereuse}, the proposed method caches the output of UniAD's frozen planning attention and updates only the regression head.
This permits repeated comparisons on fixed inputs while leaving the deployed architecture unchanged.

Nonreactive simulation evaluates plans against predefined motions of other road users~\cite{dauner2024navsim}.
Closed-loop evaluation in CARLA~\cite{dosovitskiy2017carla}, nuPlan~\cite{karnchanachari2024nuplan}, and Bench2Drive~\cite{jia2024bench2drive} also captures how a planner's actions affect subsequent observations.
A planner that proceeds farther may encounter more hazards.
Because Driving Score (DS) combines progress and penalties, two planners can obtain similar scores while responding differently to the same hazard.

The experiments evaluate UniAD~\cite{hu2023uniad} on Bench2Drive (B2D) v0.0.4~\cite{jia2024bench2drive} with the teacher disabled.
The full benchmark measures transfer after training on corrections alone from the \textsc{ADISS-20} scenario suite.
Local comparisons pair the planners on the same routes.
A separate B2D experiment varies the retention weight at a fixed training budget.

Three design choices connect training to evaluation.
\begin{itemize}
\item The \textsc{ADISS-20} suite organizes 20 routes by interaction type, complexity, and road geometry.
A control-authority gate admits corrections only from frames in which the teacher drives.
Independent autonomous drives supply retention targets.
\item A dual-source distillation objective combines route-weighted corrections with an independently normalized retention loss.
Offline tests on held-out routes distinguish changes in the trajectory head from downstream adjustments to the online plan.
\item A training and evaluation procedure reuses frozen planning features across updates and compares retention settings at equal training budgets.
A symmetric decomposition of paired driving scores separates the contributions of route progress and infraction penalties.
\end{itemize}

Sections~\ref{sec:methods} and~\ref{sec:design} describe the method and evaluation protocol.
Section~\ref{sec:results} relates prediction errors to closed-loop outcomes.
Sections~\ref{sec:discussion} and~\ref{sec:conclusion} discuss the implications for checkpoint selection and summarize the findings.

\begin{figure}[tbp]
\centering
\includegraphics[width=\linewidth]{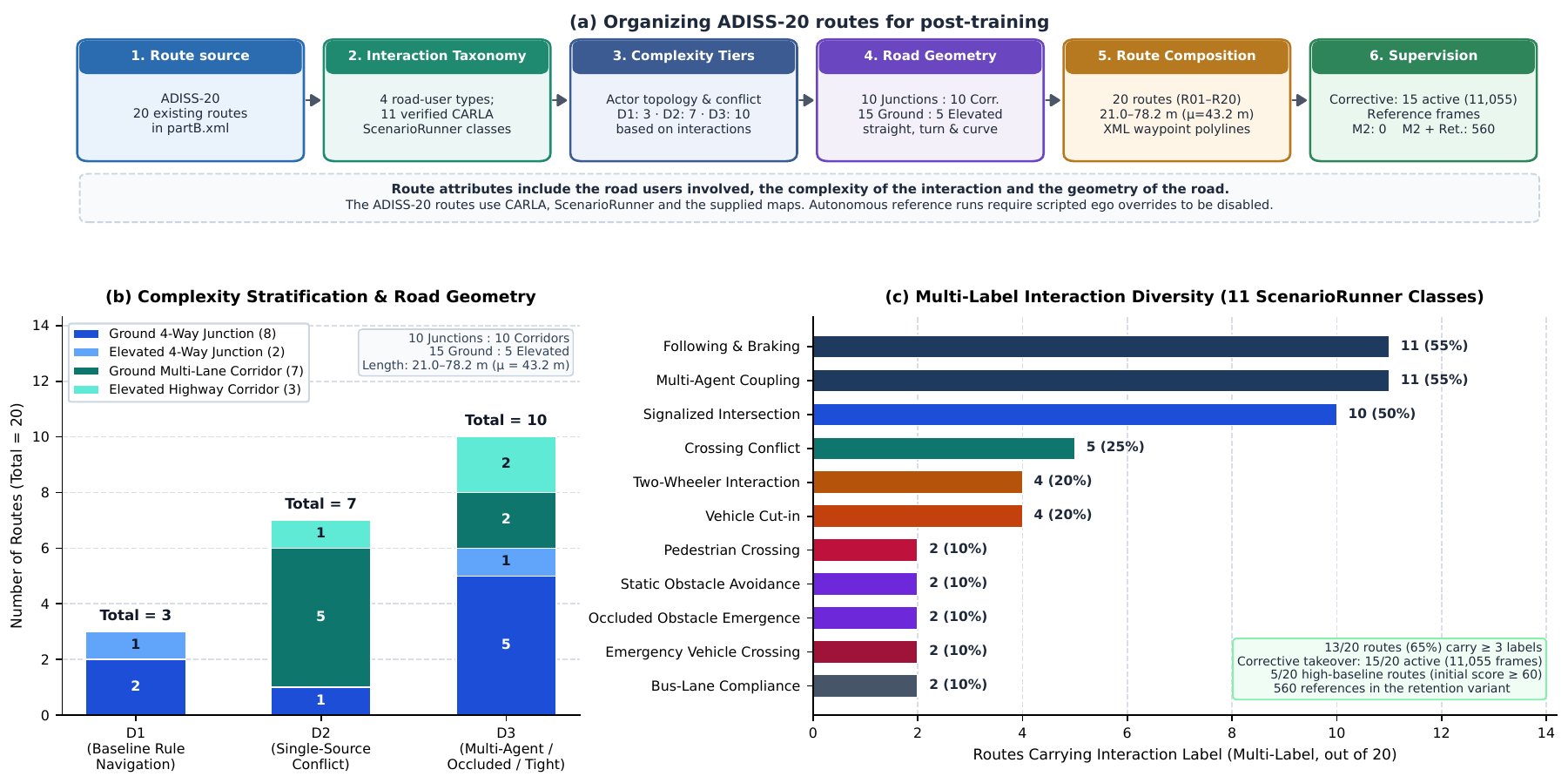}
\caption{Organization of the \textsc{ADISS-20} suite. (a)~Six stages from route selection in \texttt{partB.xml} to the collection of corrections and autonomous references. (b)~Road geometry across three levels of interaction complexity. (c)~Coverage of CARLA ScenarioRunner interaction classes. A route may belong to several classes.}
\label{fig:sources}
\end{figure}

\section{Problem Formulation and Methodology}\label{sec:methods}

The framework in Figure~\ref{fig:framework} separates two decisions.
Control authority determines which trajectory can serve as a training target.
The stage at which that trajectory is recorded determines what the retention loss preserves.
Both decisions can be studied on fixed planning inputs before examining how an updated planner behaves in closed loop.

\subsection{Control-Authority Gate and Dual-Source Formulation}
\begin{figure}[tbp]
\centering
\includegraphics[width=\linewidth]{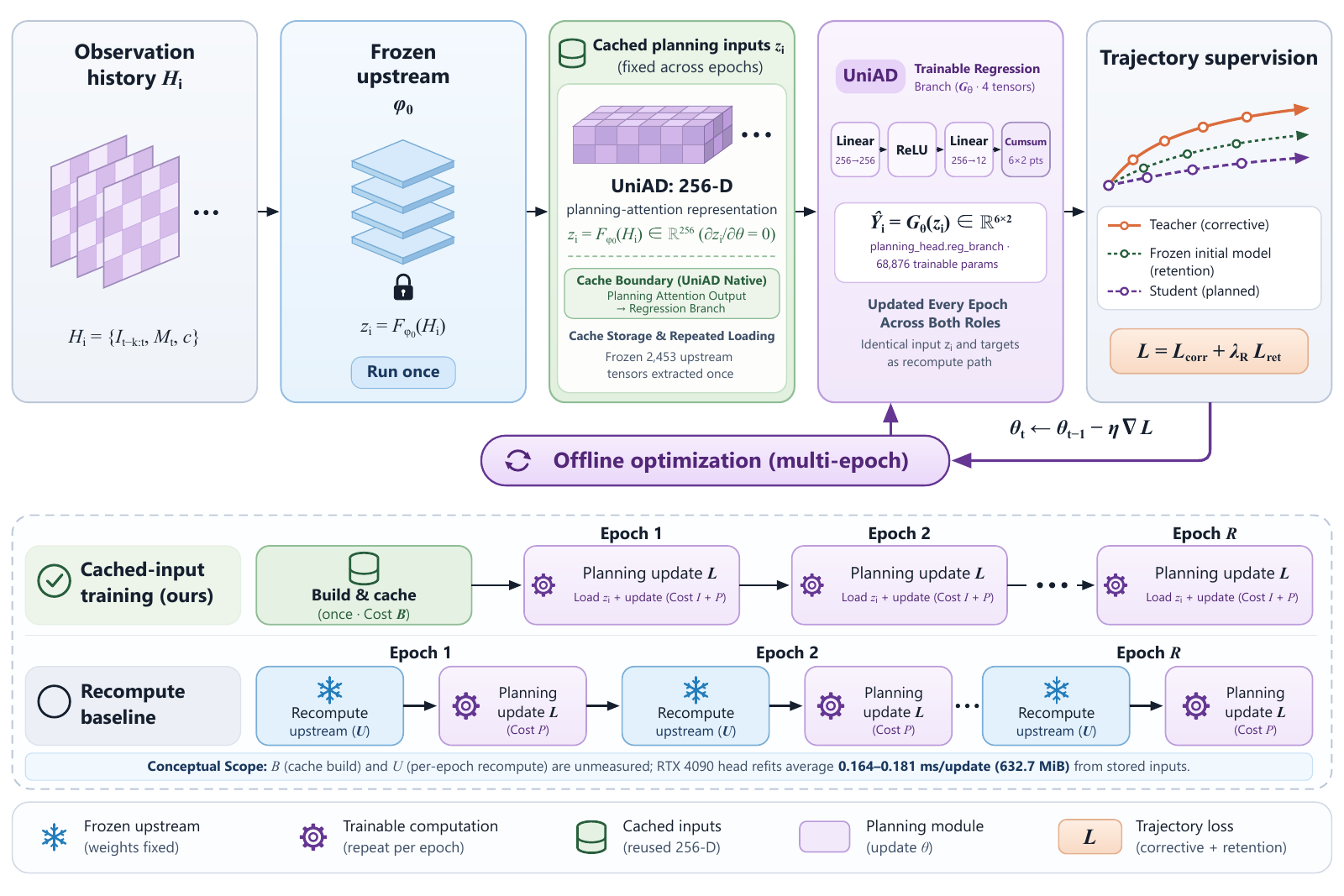}
\caption{Reuse of cached planning inputs. The upper panel shows how the frozen network computes each input once for repeated trajectory-head updates under \eqref{eq:loss}. The lower panel compares this workflow with recomputing inputs every epoch. Cache construction cost $B$ and recomputation cost $U$ were not measured on matched sensor histories. The reported timings cover head updates only.}
\label{fig:cache}
\end{figure}

For a multi-camera observation history $\mathcal{H}_i$, the frozen upstream network computes the planning input $z_i = F_{\phi_{\rm init}}(\mathcal{H}_i)$.
The trainable trajectory head $G_\theta$ accumulates predicted displacements to obtain future ego waypoints in the ground plane, $\widehat{Y}_i(\theta) = G_\theta(z_i)$.
In UniAD Base $M_0$~\cite{hu2023uniad}, the regression branch maps $z_i \in \mathbb{R}^{256}$ to six waypoints at 0.5~s intervals over a 3.0~s horizon.
Its four parameter tensors contain 68,876 trainable parameters.
Since the upstream weights $\phi_{\rm init}$ are fixed and the feature computation is independent of the head, $\partial z_i / \partial \theta = 0$.
The same cached input can therefore serve every training epoch without changing the inference pipeline, as shown in Figures~\ref{fig:framework}(b) and~\ref{fig:cache}.

During corrective rollouts, the student drives while a privileged teacher monitors the ground-truth simulator state.
A binary \emph{control-authority gate} admits a corrective pair $(z_i, Y_i^C)$ only while the teacher has control.
Each pair links the student's planning input $z_i$ to the teacher's six-waypoint command $Y_i^C$ for the same frame.
The gate excludes teacher proposals that were never applied.
The target is the plan issued at that instant.
Using the subsequent path would mix decisions made in response to later observations.
In separate rollouts, including those on the \textsc{ADISS-20} routes in Figure~\ref{fig:sources}, the frozen initial model $M_0$ drives with the teacher disabled to supply autonomous reference pairs $(z_j, Y_j^R)$.

Any trigger in Table~\ref{tab:triggers} gives the teacher control for a nominal interval of $H_T = 2.0$~s.
Further triggers within the window do not extend it.
The progress test defines desired speed as the mean length of the five segments between consecutive waypoints divided by 0.5~s.
Trapezoidal integration over 2.0~s gives the mean gap between the desired speeds of the teacher and student.
To avoid repeated takeovers for the same obstacle, the gate suppresses further triggers for that obstacle when both controllers command full braking and ego speed is at most 0.1~m/s.

\begin{table}[htbp]
\caption{Conditions for Teacher Takeover}\label{tab:triggers}
\centering\setlength{\parskip}{0pt}
\footnotesize
\setlength{\tabcolsep}{3pt}
\renewcommand{\arraystretch}{1.06}
\begin{tabularx}{\columnwidth}{@{}lY@{}}
\toprule
Condition & Decision Rule \\
\midrule
Collision & Predicted oriented boxes of the ego vehicle and a vehicle or pedestrian intersect within 3.0~s (sampled at 0.1~s) with a 0.2~m base margin, plus $\min(0.6,\,0.2t)$~m for lane-following predictions at time $t$.\\
Lane exit & No unprojected driving or parking waypoint exists, or lateral offset exceeds $\max(0,\,(w_{\rm lane}-w_{\rm ego})/2-0.2)$~m.\\
Red light & The swept vehicle footprint crosses a red-signal stop line with overlapping lateral extent.\\
Conflict & Student throttle $\ge 0.5$ with zero brake while teacher brake $\ge 0.5$ with zero throttle.\\
Stall & Teacher commands propulsion without braking while student net speed over 2.0~s is $\le 0.1$~m/s.\\
Progress gap & Under sustained teacher propulsion, the 2.0~s time-averaged teacher-minus-student desired speed reaches 0.8~m/s.\\
Recovery & Verified evasive motion, a pending static detour, or obstacle recovery requires intervention, subject to the stationary safeguard.\\
\bottomrule
\end{tabularx}
\tabnote{Control returns to the student when the window expires unless recovery from a verified static obstacle requires the teacher to apply throttle without braking.}
\end{table}

Two filters apply only to corrective data.
The first groups consecutive teacher-controlled frames sampled at 20~Hz into intervention segments.
A collision, lane departure, off-road excursion, blockage, timeout, or traffic-light infraction excludes the entire segment, including the approach to a failed recovery.
Verified transient signal events while stationary are exempt.
The second filter limits the influence of prolonged stops.
For each continuous interval in which both ego speed and initial target speed are at most 0.1~m/s, it retains at most 40 evenly spaced frames, including both endpoints.

Let $\mathcal{C}$ and $\mathcal{R}$ denote the sets of eligible corrections and autonomous references in a minibatch.
For sample $i$ with target $Y_i$, the coordinate mean squared error (MSE) over six valid waypoints is
\begin{equation}
\ell_i(Y) = \frac{1}{12}\sum_{k=1}^{6}\left\|G_\theta(z_i)_k - Y_{ik}\right\|_2^2.
\label{eq:mse}
\end{equation}
Route weights limit the influence of routes that yield many corrections.
For a sample from route $\rho(i)$ in round $r$, the weight $w_i^{(r)}$ follows from the lookup table $W_r$ as
\begin{equation}
w_i^{(r)} = \begin{cases}
W_r[\rho(i)], & \rho(i)\in\operatorname{dom}(W_r),\\
1, & \text{otherwise}.
\end{cases}
\label{eq:weight}
\end{equation}
Normalizing the two sources separately gives the distillation objective
\begin{equation}
\mathcal{L}(\theta) =
\frac{\sum_{i\in\mathcal{C}} w_i^{(r)}\ell_i(Y^C)}{\sum_{i\in\mathcal{C}} w_i^{(r)}}
+ \lambda_R \frac{\sum_{j\in\mathcal{R}} \ell_j(Y^R)}{|\mathcal{R}|},
\label{eq:loss}
\end{equation}
where a source absent from the minibatch contributes zero.
When both sources are present, the retention weight $\lambda_R$ sets the relative weight of the two mean losses independently of the sample count ratio $|\mathcal{C}|/|\mathcal{R}|$.

\subsection{Target-Stage Alignment and Route-Disjoint Diagnosis}
An autonomous reference $Y_j^R$ can be the \emph{online plan} $f_j^{\rm online}$ sent to the controller or the \emph{initial-head response} $G_{\theta_{\rm init}}(z_j)$ before post-processing.
Both use the same coordinate system and prediction horizon.
However, UniAD can refine decoded waypoints using occupancy-based collision optimization~\cite{hu2023uniad}.
Whenever this step changes a plan, $G_\theta(z_j)$ differs from $f_j^{\rm online}$ even at $\theta = \theta_{\rm init}$.
Using a frozen copy of the initial head on the same input $z_j$ aligns the reference with the output being trained.
The resulting error measures changes in the head's predictions without including downstream refinements.

To prevent leakage between adjacent frames, the offline diagnostic assigns all corrections and references from a route to the same side of the split.
Each step draws 112 corrective and 16 reference frames from independently shuffled streams.
The same minibatch indices apply to correction alone with $\lambda_R = 0$ and to both retention targets with $\lambda_R = 1$.
All variants measure reference drift against the frozen initial head.
Errors are averaged within each route and then across routes with equal weight.

\subsection{Symmetric Score Decomposition and Event Exposure}
B2D defines the Driving Score as $S = CP$, where $C$ is route completion expressed as a percentage and $P \in [0, 1]$ is the multiplier remaining after infraction penalties~\cite{jia2024bench2drive}.
For two policies evaluated on the same route, $\Delta$ denotes the value for the second policy minus that for the first.
An overbar denotes their arithmetic mean.
The score difference decomposes as
\begin{equation}
\Delta S = \underbrace{\bar{P}\,\Delta C}_{\text{progress contribution}}
         + \underbrace{\bar{C}\,\Delta P}_{\text{penalty contribution}}.
\label{eq:account}
\end{equation}
This decomposition assigns half of the interaction term to each contribution.
Computing both contributions before averaging across routes preserves the pairing between progress and penalties on each route.

A planner that travels farther has more opportunities to incur infractions.
For a route of length $L$ in meters, completed progress is $LC / 100{,}000$~km.
Each event rate divides the total count by the sum of completed progress across the same routes.
Collisions include contact with vehicles, pedestrians, and static objects.
Rule violations include running red lights or stop signs, driving outside the route lane, and failing to yield to emergency vehicles.

\section{Experimental Setup}\label{sec:design}

\subsection{Scenario Suites and Benchmark Partitions}
The experiments evaluate UniAD~\cite{hu2023uniad} on two scenario suites.
The \textsc{ADISS-20} suite draws on 20 existing urban and highway routes on the OnSite Part~B platform~\cite{wang2023onsite}.
As Figure~\ref{fig:sources} shows, the suite covers 11 interaction classes and three complexity levels, with equal numbers of junctions and corridors.
Two rounds of teacher-assisted driving yielded 11,055 eligible corrections on 15 routes.
Table~\ref{tab:weights} gives the counts by route and round.
The retention variant $M_2^{\rm ret}$ also used 560 autonomous reference frames.

\begin{table}[tbp]
\caption{\textsc{ADISS-20} Corrective Frames and Second-Round Route Weights}\label{tab:weights}
\centering\setlength{\parskip}{0pt}\footnotesize\renewcommand{\arraystretch}{1.29}
\setlength{\tabcolsep}{2.5pt}
\begin{tabular*}{\linewidth}{@{\extracolsep{\fill}}lrrrr@{\hskip 13pt}lrrrr@{}}
\toprule
Route & Round 1 & Added & Total & $W_2$ & Route & Round 1 & Added & Total & $W_2$\\
\cmidrule(r){1-5}\cmidrule(l){6-10}
R01 & 200 & 316 & 516 & 4.0000 & R11 & 120 & 0 & 120 & 4.0000\\
R02 & 442 & 1,082 & 1,524 & 1.8858 & R12 & --- & --- & --- & ---\\
R03 & 477 & 1,208 & 1,685 & 1.7045 & R13 & 151 & 0 & 151 & 4.0000\\
R04 & 375 & 355 & 730 & 2.0535 & R14 & --- & --- & --- & ---\\
R05 & 1,976 & 896 & 2,872 & 1.0000 & R15 & 348 & 453 & 801 & 3.0000\\
R06 & 160 & 0 & 160 & 4.0000 & R16 & 211 & 211 & 422 & 3.0000\\
R07 & 166 & 200 & 366 & 4.0000 & R17 & --- & --- & --- & ---\\
R08 & 483 & 441 & 924 & 3.1082 & R18 & 120 & 0 & 120 & 4.0000\\
R09 & 233 & 231 & 464 & 3.0000 & R19 & --- & --- & --- & ---\\
R10 & --- & --- & --- & --- & R20 & 200 & 0 & 200 & 4.0000\\
\midrule
\multicolumn{10}{@{}l}{\textit{All routes}\quad Round 1: 5,662\qquad Added: 5,393\qquad Cumulative: 11,055}\\
\bottomrule
\end{tabular*}
\tabnote{Dashes mark routes with high baseline scores and no eligible interventions. Second-round inverse-volume weights $W_2$ are shown to four decimal places.}
\end{table}

For Bench2Drive~\cite{jia2024bench2drive}, the official v0.0.4 route file contains 220 routes spanning 12 CARLA maps and 42 distinct scenario types.
The experiments use a split stratified by scenario family, with 132 routes for training, 44 for development, and 44 in reserve.
Historical training rollouts supplied 59,283 corrections and 9,449 online references.

The correction-only model \textsc{ADISS-20} $M_2$ used no B2D training data.
The published UniAD result provides an external reference for the full benchmark.\footnote{The external reference comes from the B2D v0.0.4 release at \url{https://github.com/Thinklab-SJTU/Bench2Drive/blob/0.0.4/docs/v004_update.md}.} Local paired comparisons and closed-loop ablations use the 44 development routes.

The offline diagnostic in Section~\ref{sec:res-diag} holds out routes within each training pool.
For \textsc{ADISS-20}, it reserves 1,343 corrections from three routes and 167 references from \texttt{R10} alone.
For B2D, it reserves 9,781 corrections from 12 routes and 1,889 references from three routes.
The remaining samples serve for fitting.

\subsection{Adaptation Configuration and Evaluation Protocol}
AdamW updates only the UniAD trajectory regression branch for 200 epochs with batches of 128.
The learning rate and weight decay are both $10^{-4}$, and the gradient norm is clipped at 1.0.
All runs use FP32 with automatic mixed precision and TF32 disabled.
On an RTX~4090, cached inputs yielded mean update times of 0.164--0.181~ms and peak memory use of 632.7~MiB.
As Figure~\ref{fig:cache} indicates, these measurements exclude feature extraction and recomputation.

The historical selection rule retained the checkpoint with the lowest training loss over the full pool.
It selected epoch~198 for both \textsc{ADISS-20} variants and epochs~192 and~197 for the B2D correction-only and mixed models, respectively.
Offline diagnostics sample epochs 1, 5, 10, 20, 50, 100, 150, and 200.
The second round of \textsc{ADISS-20} training uses the route weights in Table~\ref{tab:weights}.
All other runs use unit weights.

Historical comparisons do not isolate the effect of retention.
The \textsc{ADISS-20} retention variant $M_2^{\rm ret}$ received 18,200 updates compared with 17,400 for $M_2$.
The historical B2D checkpoints also differed in initialization or update budget.

To isolate the retention term, a separate B2D experiment compares $\lambda_R = 0$ and $\lambda_R = 1$ under a matched budget.
For each of three training seeds, the two runs share initial weights and shuffled minibatches from the full pool of corrections and online references.
Both are evaluated at epoch~200 after 107,400 updates.
Seed~1 covers all 44 development routes and seeds~2 and~3 cover a shared stratified subset of 12 routes.
This yields 68 pairs across 136 closed-loop runs.

In all closed-loop evaluations, the student drives in CARLA 0.9.15~\cite{dosovitskiy2017carla} with the teacher disabled.
Success requires completion without infractions, except those related to speed.
Failed runs retain their native scores whenever available.
Native event records take precedence over archived summaries.
Score decomposition and event rates require complete native logs for both runs in a pair.

Historical comparisons use Traffic Manager (TM) seed~0.
In the matched-budget ablation, the TM seed for each route stays fixed across training seeds and objectives.
Sensitivity checks on pairs with matched sensor settings address differences in auxiliary logging on six routes.

The 95\% percentile intervals use 10,000 paired bootstrap resamples of routes.
Sample standard deviation (SD) describes variation across routes or training seeds.
Two-sided Wilcoxon signed-rank tests use nonzero paired route differences without adjustment for multiple comparisons.
\section{Results and Analysis}\label{sec:results}

\subsection{Closed-Loop Driving Performance on Bench2Drive}\label{sec:res-closedloop}

The full benchmark measures transfer from \textsc{ADISS-20} to Bench2Drive.
The local evaluation compares five checkpoints on the same development routes.
Only the latter provides route-level pairs with the initial planner.

\begin{table}[htbp]
\caption{UniAD Performance Across All 220 Bench2Drive v0.0.4 Routes}\label{tab:full220}
\centering\setlength{\parskip}{0pt}\footnotesize\renewcommand{\arraystretch}{1.10}
\setlength{\tabcolsep}{3.0pt}
\begin{tabular*}{\columnwidth}{@{\extracolsep{\fill}}lrrr@{}}
\toprule
Evaluation & Routes & Mean DS & Median DS\\
\midrule
UniAD (published reference) & 220 & 38.69 & ---\\
\textsc{ADISS-20} $M_2$ (local 220-route) & 220 & \textbf{44.19} & 31.16\\
\midrule
\multicolumn{4}{@{}l}{\emph{\textsc{ADISS-20} $M_2$ by terminal state}}\\
\quad Completed & 102 & 70.67 & 67.50\\
\quad TickRuntime & 84 & 22.52 & 23.35\\
\quad Blocked & 34 & 18.32 & 17.46\\
\bottomrule
\end{tabular*}
\tabnote{The published reference provides only the mean Driving Score. The last three rows partition the local runs by terminal state. Unfinished drives retain their native scores.}
\end{table}

\emph{Transfer across benchmarks.}
Trained on teacher corrections from \textsc{ADISS-20} alone, $M_2$ scored 44.19 across all 220 routes in Table~\ref{tab:full220}.
This mean exceeds the published UniAD score of 38.69 by 5.50 points.
Because the reference comes from a separate evaluation, the gap may reflect differences in the evaluation protocol as well as in the planner.

\begin{figure}[htbp]
\centering
\includegraphics[width=.64\linewidth]{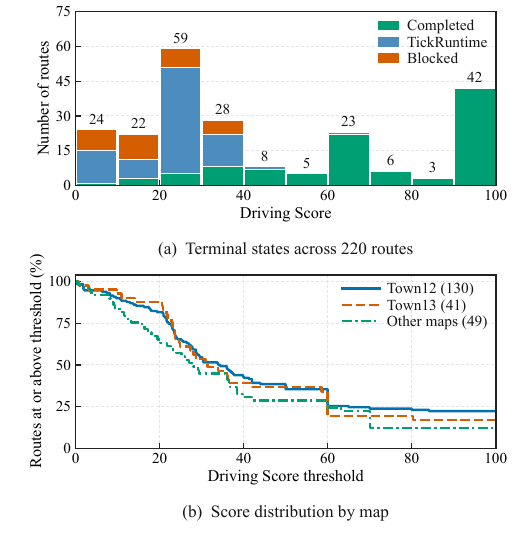}
\caption{Student-only Driving Scores for \textsc{ADISS-20} $M_2$ on Bench2Drive. (a)~Each bar groups routes by score and terminal state. All 42 routes in the highest bin scored 100. (b)~Each curve gives the fraction of routes reaching a given score threshold, grouped by map.}
\label{fig:full220}
\end{figure}

In Figure~\ref{fig:full220}, perfect runs account for the entire top bin and lift the mean above the median.
Partial credit also matters.
Of the 118 unfinished drives, 116 earned positive scores.
The mean was 46.42 on Town12 and 40.98 on the other maps combined.

\begin{table}[tbp]
\centering\setlength{\parskip}{0pt}
\caption{Student-Only Performance on 44 Development Routes by Checkpoint}\label{tab:history}
\fontsize{8}{9.6}\selectfont\renewcommand{\arraystretch}{1.10}
\setlength{\tabcolsep}{1.45pt}
\begin{tabular*}{\textwidth}{@{\extracolsep{\fill}}lrrr rrr rrr r@{}}
\toprule
&\multicolumn{3}{c}{Driving Score}&\multicolumn{3}{c}{Paired Change vs.\ Local $M_0$}&\multicolumn{3}{c}{Terminal State}&\\
\cmidrule(lr){2-4}\cmidrule(lr){5-7}\cmidrule(lr){8-10}
Checkpoint & Mean & Median & SD & Mean & 95\% Interval & $+\,/\,{=}\,/\,-$ & Completed & Timeout & Blocked & Logs\\
\midrule
UniAD Base $M_0$ & 46.31 & \textbf{35.52} & 36.88 & --- & --- & --- & 19 & 17 & 8 & 41\\
\textsc{ADISS-20} $M_2$ & \textbf{47.19} & 34.06 & 32.82 & $+0.88$ & $[-8.54,\,10.28]$ & 17/17/10 & 20 & 17 & 7 & 41\\
\textsc{ADISS-20} $M_2^{\rm ret}$ & 44.55 & 33.12 & 31.03 & $-1.76$ & $[-10.22,\,6.00]$ & 14/16/14 & \textbf{23} & \textbf{15} & \textbf{6} & 44\\
B2D correction & 40.15 & 30.65 & 31.28 & $-6.16$ & $[-16.24,\,3.85]$ & 13/11/20 & 10 & 25 & 9 & 44\\
B2D mixed & 37.22 & 33.22 & \textbf{25.25} & $-9.09$ & $[-19.51,\,1.12]$ & 17/6/21 & 8 & 29 & 7 & 38\\
\bottomrule
\end{tabular*}
\tabnote{SD is the standard deviation across routes. Signs count gains, ties, and losses relative to $M_0$ before rounding. The last column counts routes with complete event records. Archived summaries supply three missing $M_0$ scores. Using the summary values where records disagree gives a baseline mean of 46.16 and a paired difference of $+1.02$ for $M_2$.}
\end{table}

Excluding the development routes leaves a mean of 43.10 across the remaining 176 routes.
Substituting the earlier development runs for the corresponding benchmark runs gives a full-route mean of 43.92.
Excluding routes changes the mix of scenarios, whereas substituting attempts leaves that mix unchanged.

\emph{Paired comparison with the local baseline.}
On the 44 development routes, $M_2$ ranked first by mean Driving Score in Table~\ref{tab:history}.
Its advantage over the local $M_0$ was only 0.88 points.
The median change was zero and the 95\% interval ranged from $-8.54$ to $10.28$.
The Wilcoxon test gave $p=0.562$.

Both historical B2D adaptations scored below $M_0$ despite access to a larger correction pool.
Within \textsc{ADISS-20}, the retention variant completed the most routes yet scored 2.64 points below $M_2$.
Differences in training budgets and initialization limit what these comparisons can establish about either the data source or retention.
Separating these factors requires comparing objectives at a fixed training budget.

\subsection{Diagnosing the Offline--Closed-Loop Gap}\label{sec:res-diag}

On routes excluded from fitting, agreement with the teacher measures how well the planner generalizes a correction.
Agreement with the initial head measures how much of its response to routine traffic survives the update.

\begin{figure}[ht]
\centering
\includegraphics[width=\linewidth]{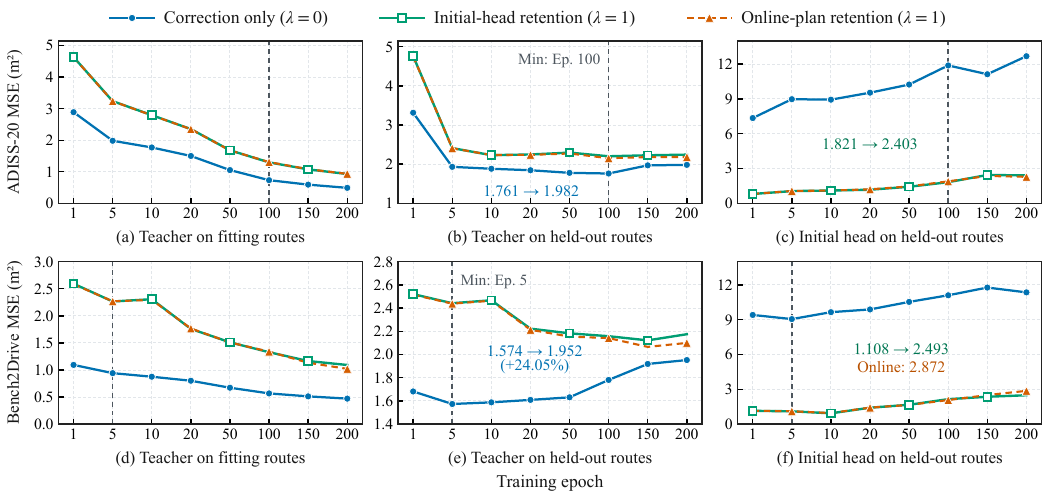}
\caption{Prediction errors on disjoint routes for \textsc{ADISS-20} above and B2D below. The first two columns compare teacher fit on training and held-out routes. The last column measures drift from the initial head on held-out references. Dashed lines mark the earliest sampled minimum in held-out teacher error under correction alone. Epochs are equally spaced for display. Markers on retention curves alternate for legibility.}
\label{fig:offline}
\end{figure}

\emph{When training and held-out errors diverge.}
Under correction alone, held-out teacher error reached its lowest sampled value at epoch~5 on B2D and epoch~100 on \textsc{ADISS-20}.
As Figure~\ref{fig:offline} shows, B2D training error halved between epochs~5 and~200 while held-out error rose by 24.05\%.
On \textsc{ADISS-20}, held-out error rose more slowly after its minimum.

Adding retention changed the pattern.
With targets from the initial head, B2D teacher error on held-out routes was lower at epoch~200 than at epoch~5.
Over the same interval, disagreement with the initial head more than doubled on held-out reference routes, even as it fell on the fitting routes.
Table~\ref{tab:offline} shows a similar separation on \textsc{ADISS-20}.
Close agreement with the initial planner on the training pool therefore gives little assurance that its behavior will persist elsewhere.

\begin{table}[ht]
\caption{Route-Disjoint Prediction Errors at Matched Update Counts}\label{tab:offline}
\centering\setlength{\parskip}{0pt}\footnotesize\renewcommand{\arraystretch}{1.10}
\setlength{\tabcolsep}{2.8pt}
\begin{tabular*}{\columnwidth}{@{\extracolsep{\fill}}llrrrr@{}}
\toprule
&& \multicolumn{2}{c}{Teacher MSE} &\multicolumn{2}{c}{Initial-Head MSE}\\
\cmidrule(lr){3-4}\cmidrule(l){5-6}
Epoch & Target & Fit & Held Out & Fit & Held Out\\
\midrule
\multicolumn{6}{@{}l}{\emph{\textsc{ADISS-20}}}\\
100 & None & 0.734 & 1.761 & 12.734 & 11.879\\
100 & Head & 1.298 & 2.202 & 0.041 & 1.821\\
100 & Online & 1.307 & 2.152 & 0.041 & 1.894\\
200 & None & 0.491 & 1.982 & 13.985 & 12.675\\
200 & Head & 0.929 & 2.243 & 0.034 & 2.403\\
200 & Online & 0.934 & 2.184 & 0.034 & 2.285\\
\midrule
\multicolumn{6}{@{}l}{\emph{Bench2Drive (B2D)}}\\
5 & None & 0.942 & 1.574 & 10.110 & 9.053\\
5 & Head & 2.265 & 2.442 & 1.046 & 1.108\\
5 & Online & 2.269 & 2.438 & 1.040 & 1.112\\
200 & None & 0.471 & 1.952 & 10.715 & 11.354\\
200 & Head & 1.092 & 2.175 & 0.166 & 2.493\\
200 & Online & 1.021 & 2.100 & 0.209 & 2.872\\
\bottomrule
\end{tabular*}
\tabnote{Entries are route means of coordinate MSE in m$^2$. None uses $\lambda_R=0$. Head and Online use $\lambda_R=1$ with different training targets. The last two columns always measure drift from $G_{\theta_{\rm init}}$.}
\end{table}

\emph{Target-stage alignment.}
Before any parameter update, the initial head already differed from the online plan.
The mean squared discrepancy was 0.02704~m$^2$ on B2D and 0.00341~m$^2$ on \textsc{ADISS-20}.
Evaluating a frozen copy of the head on the same inputs reduced both discrepancies to numerical precision.
Replaying the last frozen attention block also reproduced the cached B2D inputs to within a maximum absolute error of $1.19\times10^{-6}$.

Using the initial head removes the discrepancy at initialization, but it need not minimize drift after training.
At epoch~200, the aligned target yielded less held-out drift than the online target on B2D, whereas the ordering reversed on \textsc{ADISS-20} in Table~\ref{tab:offline}.

\emph{Braking demands in teacher trajectories.}
The teacher sometimes prescribed little movement while the vehicle was still traveling at speed.
Synchronized speed was available for 11,694 corrective frames from 22 B2D routes.
In 123 of these frames, the vehicle was moving faster than 2~m/s but the target path covered less than 0.1~m over the next 3~s.

The first waypoint provides a second measure of braking demand.
Let $d$ be the chord length from the current position to that waypoint and $v$ the current speed.
Assuming constant deceleration over $\Delta t=0.5$~s gives the equivalent deceleration
\begin{equation}
a_{\rm eq} = \frac{2}{\Delta t}\left(v - \frac{d}{\Delta t}\right),
\label{eq:decel}
\end{equation}
which exceeded 8~m/s$^2$ in 261 frames, or 2.232\% of the synchronized sample.
Applying the same threshold to the alternative estimate $(v-d/\Delta t)/\Delta t$ flagged only 0.385\% of frames.
Both quantities describe the demand implied by a target trajectory.
Neither measures the acceleration executed by the vehicle.

In \textsc{ADISS-20}, 4,954 of 11,055 corrective frames had zero displacement at every waypoint.
This count describes target geometry alone.
Without the speed condition used above, it cannot be interpreted as a comparable rate of abrupt braking.

\subsection{Progress--Penalty Trade-Offs and Matched-Budget Retention}\label{sec:res-decomp}

Two policies can earn similar scores for different reasons.
A longer drive can incur more penalties, while early termination can prevent the vehicle from reaching a conflict.
The decomposition in \eqref{eq:account} separates the contribution of progress from that of the penalty multiplier.
Event rates then indicate which infractions accompanied each change.

\begin{table}[htbp]
\caption{\textsc{ADISS-20} Transfer on Routes With Complete Paired Event Logs}\label{tab:events}
\centering\setlength{\parskip}{0pt}\footnotesize\renewcommand{\arraystretch}{1.10}
\setlength{\tabcolsep}{3.0pt}
\begin{tabular*}{\columnwidth}{@{\extracolsep{\fill}}lrr rr@{}}
\toprule
&\multicolumn{2}{c}{38 Pairs}&\multicolumn{2}{c}{41 Pairs}\\
\cmidrule(lr){2-3}\cmidrule(l){4-5}
Metric & $M_0$ & $M_2$ & $M_2$ & $M_2^{\rm ret}$\\
\midrule
Completion (\%) & 60.65 & 71.47 & 71.47 & 73.21\\
Penalty multiplier & 0.743 & 0.648 & 0.655 & 0.592\\
Completed routes & 16 & 17 & 19 & 21\\
Successful routes & 9 & 8 & 9 & 6\\
Completed progress (km) & 2.6052 & 2.9420 & 3.2234 & 3.3628\\
Collision routes & 17 & 23 & 25 & 29\\
Collisions & 27 & 35 & 37 & 47\\
Collisions/km & 10.364 & 11.896 & 11.479 & 13.977\\
Red-light events & 0 & 5 & 5 & 4\\
Rule events & 9 & 15 & 15 & 18\\
Rule events/km & 3.455 & 5.098 & 4.654 & 5.353\\
\bottomrule
\end{tabular*}
\tabnote{Each rate divides the total event count by completed progress in the same column. The $M_0$ and $M_2$ runs in each pair used the same GPU and Traffic Manager seed~0.}
\end{table}

\begin{figure}[ht]
\centering\captionsetup{skip=9pt}
\includegraphics[width=\linewidth]{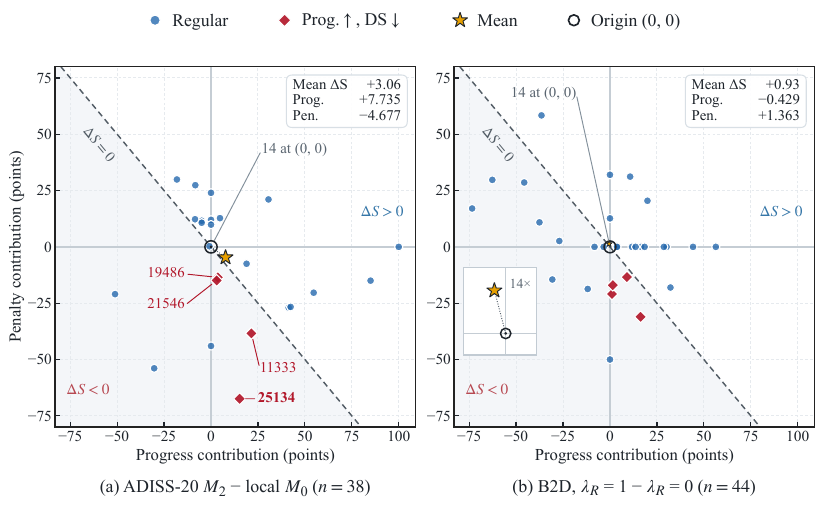}
\caption{Progress and penalty contributions to paired Driving Score changes under \eqref{eq:account}. The shaded side of the diagonal indicates a score loss up to rounding. Red diamonds mark greater progress with a lower score. Blue circles denote other nonzero pairs. Stars mark the means of all pairs, including 14 at the origin in each panel. The inset in (b) enlarges the origin by $14\times$.}
\label{fig:contrib}
\end{figure}

\emph{Greater progress with more infractions.}
On the 38 routes with complete event records for both $M_0$ and $M_2$, mean completion rose by 10.82 percentage points.
Penalties absorbed much of the resulting score gain, leaving a net increase of 3.06 points in Figure~\ref{fig:contrib}(a).
On the six routes without complete event records, $M_2$ scored 12.94 points below $M_0$ on average, reducing the advantage on the full development split to 0.88 points.

Table~\ref{tab:events} shows that collisions and rule violations increased even per kilometer of completed progress.
Four routes illustrate how an increase in completion can coincide with a lower score.
On Route~25134, for example, $M_2$ covered 95.89\% of the route compared with 70.24\% for $M_0$.
Three collisions and a lane violation reduced its score to 18.06.

The comparison of $M_2$ with $M_2^{\rm ret}$ uses a different set of 41 routes with complete event records.
The retention variant completed two more routes but achieved three fewer successes.
Its mean score fell by 5.02 points, of which penalties accounted for 3.92.
Collision density also rose.
Completing more routes therefore did not translate into more successful drives.

\emph{Retention at a fixed update budget.}
The matched B2D comparison holds the initialization, batch sequence, and number of updates fixed within each training seed.
Adding retention reduced training error against the reference by 97.98\% but increased teacher error by 84.60\%.
The pooled average displacement error nevertheless fell.
As Table~\ref{tab:seed} illustrates, a single error over both sources can obscure a loss of accuracy precisely on the frames that prompted intervention.

\begin{table}[ht]
\caption{Matched-Budget B2D Training Fit and 12-Route Scores Across 3 Seeds}\label{tab:seed}
\centering\setlength{\parskip}{0pt}\normalsize\renewcommand{\arraystretch}{1.38}
\setlength{\tabcolsep}{2pt}
\begin{tabular*}{\columnwidth}{@{\extracolsep{\fill}}lrrr@{}}
\toprule
Metric & $\lambda_R=0$ & $\lambda_R=1$ & Difference\\
\midrule
Reference MSE (m$^2$) & $10.660\pm0.437$ & $0.215\pm0.035$ & $-10.445\pm0.456$\\
Teacher MSE (m$^2$) & $0.495\pm0.006$ & $0.913\pm0.030$ & $+0.419\pm0.036$\\
Mixed ADE (m) & $1.028\pm0.007$ & $0.760\pm0.006$ & $-0.269\pm0.004$\\
\midrule
Driving Score & $27.63\pm2.59$ & $33.77\pm6.49$ & $+6.14\pm3.91$\\
\bottomrule
\end{tabular*}
\tabnote{Values are means and sample SDs across three training seeds, with 107,400 updates per arm. Differences precede rounding. The first three rows describe training fit. ADE denotes average displacement error. The last row covers the 12 shared development routes.}
\end{table}

\newpage
Across all 44 development routes, seed~1 yielded mean scores of 43.01 without retention and 43.95 with retention.
The paired difference was $+0.93$ points before rounding, with a 95\% interval from $-6.24$ to $8.00$.
The median difference was zero and the Wilcoxon test gave $p=0.855$.

Retention improved the score on 16 routes, left it unchanged on 14, and lowered it on 14.
Figure~\ref{fig:contrib}(b) shows how this small net change arose.
In contrast to \textsc{ADISS-20} transfer, the penalty contribution was positive and the progress contribution negative.

The event records help explain the difference.
Five fewer lane departures accounted for much of the fall in rule violations.
Both arms recorded 21 collisions, but the shorter distance with retention raised the collision rate slightly, as shown in Table~\ref{tab:rates}.
With retention, three fewer drives reached the destination and three more ended in blockage.

\newpage
\begin{table}[ht]
\caption{Exposure-Normalized Event Rates in the Matched-Budget B2D Ablation}\label{tab:rates}
\centering\setlength{\parskip}{0pt}\footnotesize\renewcommand{\arraystretch}{1.10}
\setlength{\tabcolsep}{2.4pt}
\begin{tabular*}{\columnwidth}{@{\extracolsep{\fill}}lrrrrrr@{}}
\toprule
Routes $\times$ Seeds & $\lambda_R$ & Dist. (km) & Coll. & /km & Rules & /km\\
\midrule
$44\times1$ & 0 & 2.8319 & 21 & 7.415 & 13 & 4.591\\
$44\times1$ & 1 & 2.7440 & 21 & 7.653 & 7 & 2.551\\
\midrule
$12\times3$ & 0 & 1.4487 & 14 & 9.664 & 4 & 2.761\\
$12\times3$ & 1 & 1.6393 & 17 & 10.371 & 5 & 3.050\\
\bottomrule
\end{tabular*}
\tabnote{Distance is completed progress. Each subset row pools 36 runs and overlaps the full split. For seed~1 the mean score change was $+1.81$ on 39 pairs with matched sensors and $+1.86$ on 38 pairs without auxiliary bird's-eye-view capture.}
\end{table}

\begin{figure}[ht]
\centering
\includegraphics[width=.80\linewidth]{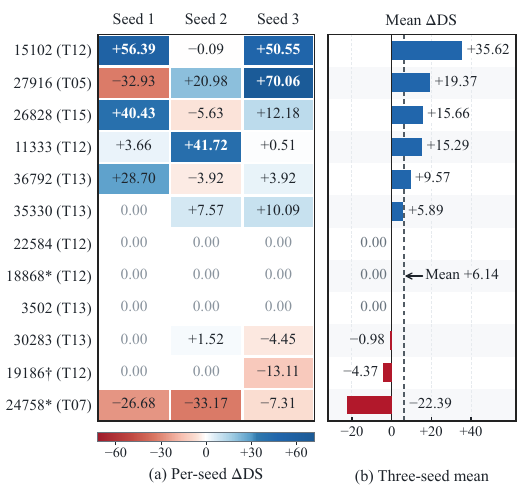}
\caption{Effect of retention on 12 shared B2D routes under fixed traffic. Changes subtract the score at $\lambda_R=0$ from that at $\lambda_R=1$. (a)~Blue indicates gains and red indicates losses across training seeds. White marks ties. (b)~Bars rank routes by their mean change across seeds. The dashed line marks the overall mean. $^{*}$Image logging and the auxiliary sensor differed between arms for seed~1. $^{\dagger}$Both seed~1 runs raised a warning after scoring. Both native scores are retained.}
\label{fig:shared}
\end{figure}

\begin{samepage}
Across the 12 routes common to all three seeds, retention yielded a larger mean change of $+6.14$ points.
Yet the route-clustered 95\% interval ranged from $-1.82$ to $14.03$, and the direction of change reversed across seeds on five routes in Figure~\ref{fig:shared}.
Even with seed~1 fixed, the mean change was $+5.80$ on this subset and $-0.89$ on the other 32 routes.
The larger mean on the subset thus depends in part on which routes enter the comparison.
\par\end{samepage}

The route means in Figure~\ref{fig:shared} show why averaging over seeds leaves this sensitivity intact.
A few large gains lift the subset mean, while several routes yield nearly identical scores under both objectives.
Repeating the same encounters can reveal variation within each route, but it cannot extend the comparison to other kinds of traffic.

\newpage
\subsection{Qualitative Fixed-Input Trajectory Analysis}\label{sec:res-qual}

\begin{figure}[htbp]
\centering
\includegraphics[width=\linewidth]{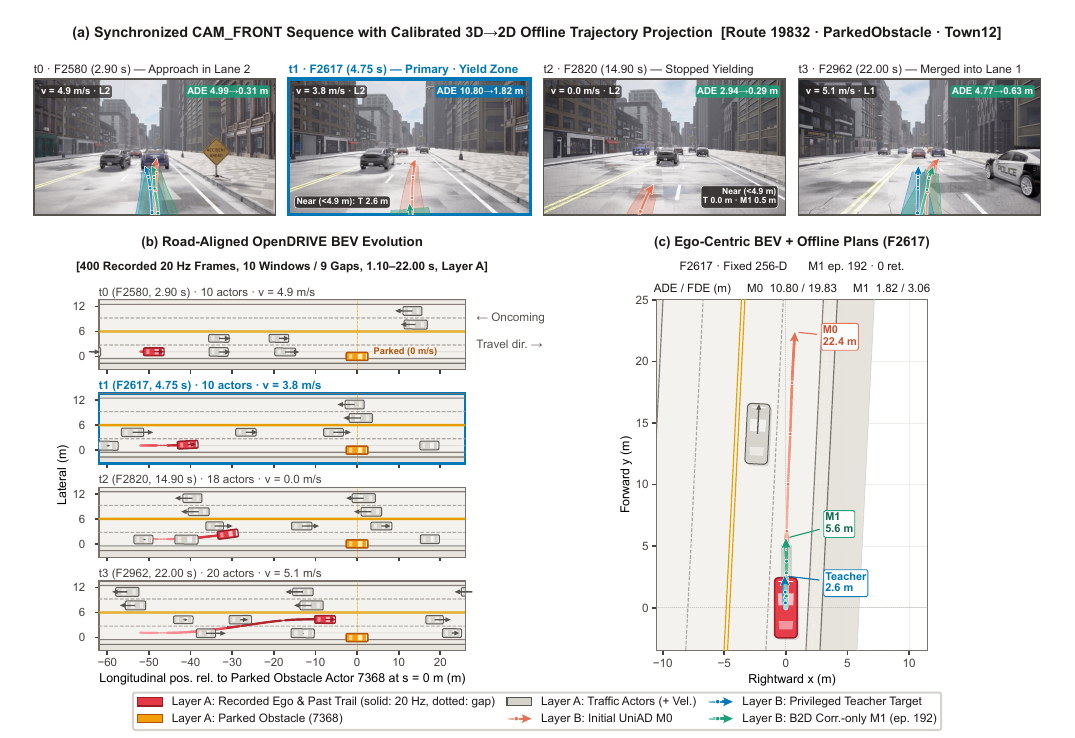}
\caption{Offline replay of a parked-obstacle encounter on Route~19832 in Town12. (a)~The camera sequence follows the recorded vehicle from approach through yielding and stopping to the lane change. (b)~Road coordinates show its path relative to surrounding traffic. (c)~The initial and adapted heads receive the same input at the yield point. Their predicted trajectories are shown alongside the teacher target.}
\label{fig:qual_seq}
\end{figure}

\begin{figure}[tbp]
\centering
\includegraphics[width=.885\linewidth]{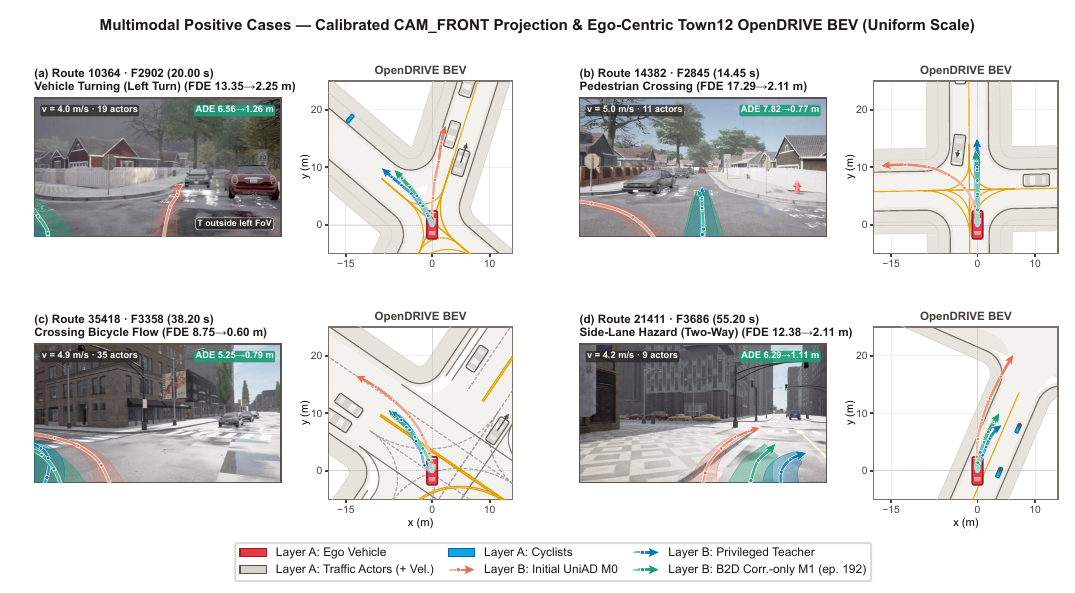}
\caption{Four Town12 encounters in which the adapted head follows the teacher more closely. The camera and map views show (a)~a left turn across traffic, (b)~a pedestrian crossing, (c)~crossing cyclists, and (d)~a hazard in the adjacent lane. Arrows in the error labels indicate the change from the initial to the adapted prediction.}
\label{fig:qual_pos}
\end{figure}

\begin{figure}[!h]
\centering
\includegraphics[width=.885\linewidth]{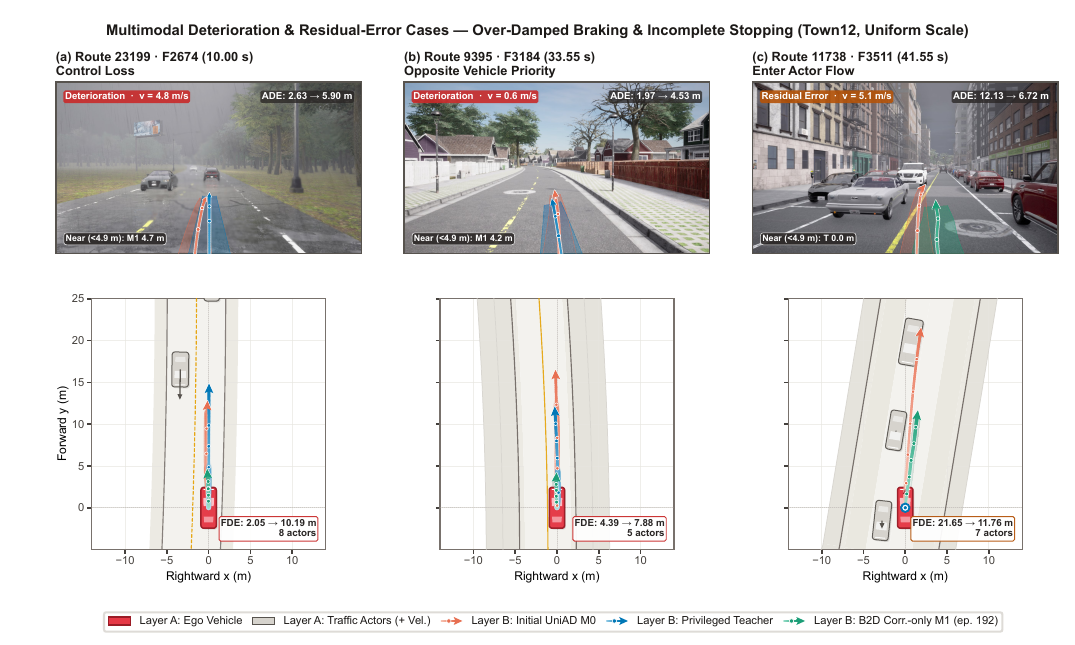}
\caption{Fixed-input replay of three Town12 encounters. In (a) and (b), the adapted head predicts too little forward travel even though the teacher and initial planner agree on continued motion. In (c), the prediction moves closer to a stationary target but still extends beyond it. Errors measure deviations of the predicted waypoints from the teacher target.}
\label{fig:qual_neg}
\end{figure}

Figures~\ref{fig:qual_seq}--\ref{fig:qual_neg} compare the initial and adapted heads on eight recorded Town12 encounters from the B2D training pool.
Both heads receive the same cached features at each frame.
The adapted head comes from the historical B2D correction-only checkpoint at epoch~192, labeled $M_1$ in the figures.
It is distinct from the \textsc{ADISS-20} model evaluated on the full benchmark.
Calibrated camera views locate the conflict.
The corresponding OpenDRIVE maps place each prediction relative to lane boundaries and other traffic.
Average displacement error measures agreement with the teacher along the path, whereas final displacement error measures agreement at its endpoint.
The figures abbreviate these measures as ADE and FDE.

Each overlay starts from one recorded state and shows a plan for the next three seconds.
The subsequent camera frames follow the recorded drive.
They cannot reveal what would have happened had the vehicle followed either predicted path.

\emph{Yielding before a lane change.}
In Figure~\ref{fig:qual_seq}, a parked vehicle blocks the current lane.
Before merging, the planner must decide how far to advance while waiting for a gap.
At the yield point, the initial planner projects 22.4~m ahead.
The adapted head shortens that projection to 5.6~m, much closer to the teacher's 2.6~m target.
At standstill, both the teacher and the adapted head predict little movement.
Once the recorded vehicle has merged, the adapted prediction again extends along the lane.
The sequence shows why the yield point is informative.
An indiscriminate preference for shorter paths could reduce the error while stopped but would leave the prediction short of the teacher once traffic starts moving again.

\newpage
\emph{Path direction and forward travel.}
The paired views in Figure~\ref{fig:qual_pos} distinguish changes in path shape from changes in distance.
At the left turn, the initial path continues ahead while the adapted path curves into the intended lane.
At the pedestrian crossing, adaptation reduces lateral drift.
In the encounters with crossing cyclists and an adjacent-lane hazard, the adapted head shortens the predicted path.
In both cases the endpoint moves closer to the teacher target.

\emph{When the plan falls short or overshoots.}
On Routes~23199 and~9395 in Figure~\ref{fig:qual_neg}, the initial planner and the teacher agree that the vehicle should continue for 12--15~m.
The adapted head predicts less than 5~m in each case.
Route~11738 illustrates the converse problem.
The teacher requests an immediate stop while the vehicle is moving at 5.1~m/s.
Adaptation reduces the endpoint error but still leaves a substantial overshoot.

In the first two cases, adaptation increases an error that was small to begin with.
In the last case, the error decreases but the planned endpoint still lies beyond the requested stop.
Together, the examples distinguish deterioration from incomplete correction.
Fixed-input replay cannot establish whether either prediction would cause a collision, timeout, or blockage in closed loop.
\FloatBarrier
\section{Discussion}\label{sec:discussion}
\setlength{\parskip}{7pt plus 0.5pt minus 0.5pt}

\subsection{Choosing a Reference and a Stopping Point}
Preserving a trajectory head and imitating a complete planner are different objectives.
If the goal is to retain the response of the original trajectory head, a frozen copy of that head provides a reference on the same input and at the same stage of computation.
An online plan answers a different question.
It incorporates any changes made by the downstream collision optimizer, so its discrepancy with the updated head can include an error that was already present before training.

The distinction matters when selecting a checkpoint.
A decrease in teacher error on fitting routes may coincide with poorer agreement on other routes.
Even when teacher agreement improves on held-out routes, the planner may depart further from the initial response on routine maneuvers.
Both errors should inform checkpoint selection.

One prospective stopping rule is to specify an acceptable bound on held-out reference error before training.
Among checkpoints that satisfy the bound, the one with the lowest held-out teacher error would be selected.
The different timings of the error minima in Figure~\ref{fig:offline} argue against transferring a fixed epoch count between scenario pools.
The proposed rule still requires evaluation in closed loop.

\subsection{Interpreting Progress and Penalties}
A vehicle that stops before a junction has no opportunity to collide with crossing traffic there.
A vehicle that proceeds encounters the conflict and may still finish despite incurring a penalty.
Completion alone favors the latter outcome, while a count of infractions alone can favor the former.

The paired comparisons in Figure~\ref{fig:contrib} illustrate why a small net change in score can mask different behaviors.
With \textsc{ADISS-20} corrections, greater progress outweighed heavier penalties on routes with complete event records.
Collision and rule-violation rates also increased after accounting for distance.
With B2D retention, fewer rule violations accompanied more blockages.
Normalization accounts for distance, but routes of equal length can still expose a planner to very different conflicts.
Terminal states and event rates remain necessary for interpreting each contribution.

\subsection{Scope and Limitations}
The full benchmark measures how a planner adapted on \textsc{ADISS-20} performs across Bench2Drive.
A local $M_0$ run on the same full benchmark would be needed to separate adaptation from differences in evaluation conditions.
The development routes provide a local contrast, but their limited mileage and the variability across routes leave considerable uncertainty about the effects of correction and retention.
The 12 routes repeated across training seeds are part of the development split.
They provide no independent test of a checkpoint chosen on those routes.
A prospective evaluation would need to fix the stopping rule and retention weight before scoring the selected planner.

All experiments update a single UniAD regression head.
Decoders that adapt earlier layers require a different cache boundary.
The timings cover cached head updates alone.
An end-to-end comparison would require timing cache construction and full recomputation on the same sensor histories.

\newpage
\section{Conclusion}\label{sec:conclusion}
The proposed framework separates recovery maneuvers under teacher control from routine driving by the initial planner.
Matching the reference to the output of the trainable head makes it possible to measure how much that head changes during adaptation.

On the development routes with paired event records, UniAD adapted with corrections alone made more progress than the initial planner, but it also incurred more infractions per kilometer.
In a separate comparison at a fixed training budget, retention reduced disagreement with the initial planner during training.
The closed-loop results did not establish a consistent score gain.
Together, the findings motivate a practical test for a post-trained planner.
It should yield when a conflict arises and resume progress once the road clears.
\begingroup
\small
\interlinepenalty=10000
\bibliography{references}
\endgroup
\end{document}